\documentclass[10pt,twocolumn,letterpaper]{article}

\usepackage[pagenumbers]{cvpr}  % camera-ready style; shows authors

\usepackage{booktabs}
\usepackage{array}
\usepackage{amssymb}
\usepackage{dblfloatfix}

\usepackage{tikz}
\usetikzlibrary{arrows.meta,positioning,fit,calc,backgrounds,decorations.pathreplacing}
\usepackage{pgfplots}
\pgfplotsset{compat=1.18}
\usepgfplotslibrary{groupplots}

\definecolor{mcA}{HTML}{3B6EA5}   % teacher A / blue
\definecolor{mcB}{HTML}{C97B3D}   % reviewer B / orange
\definecolor{mcC}{HTML}{3A8F85}   % verifier C / teal
\definecolor{mcOk}{HTML}{4C8A4F}  % accepted
\definecolor{mcNo}{HTML}{B0563F}  % rejected
\definecolor{mcD}{HTML}{6A5A9C}    % decision points / purple
\definecolor{mcInk}{HTML}{2B2B2B}
\definecolor{mcMut}{HTML}{6B6B6B}
\definecolor{mcBar}{HTML}{5B84A8} % fig3 primary bar color
\definecolor{mcHi}{HTML}{DD8452}  % fig3 highlight color

\usepackage[most]{tcolorbox}
\newcommand{\promptbadge}[2]{\tikz[baseline=(b.base)]\node[circle,fill=white,text=#1,inner sep=0pt,minimum size=1.15em,font=\footnotesize\bfseries](b){#2};}
\newcommand{\promptfont}{\fontfamily{zi4}\fontsize{7.2}{9}\selectfont\def\{{\char`\{\relax}\def\}{\char`\}\relax}}
\newtcolorbox{promptbox}[4]{%
  enhanced, sharp corners=south, arc=3pt,
  colframe=#1, colback=white, colbacklower=#1!7, colbacktitle=#1,
  boxrule=0pt, toprule=0pt, bottomrule=0.8pt, leftrule=0pt, rightrule=0pt,
  borderline west={1.2pt}{0pt}{#1},
  left=7pt, right=7pt, top=5pt, bottom=5pt, middle=5pt,
  toptitle=2.5pt, bottomtitle=2.5pt, lefttitle=6pt, righttitle=7pt,
  fonttitle=\small\bfseries\color{white},
  title={\promptbadge{#1}{#2}\enspace #3\hfill{\normalfont\footnotesize\itshape #4}},
  segmentation hidden,
  before skip=7pt, after skip=9pt,
  before upper={\footnotesize\raggedright\color{mcInk}},
  before lower={\promptfont\raggedright\color{mcInk}},
  code={\def\promptcolor{#1}}}
\newcommand{\promptfield}[1]{\par\noindent\hangindent=4.1em\hangafter=1\makebox[4.1em][l]{\textcolor{\promptcolor}{\scshape\bfseries #1}}}
\newcommand{\promptschema}[1]{{\promptfont #1}}
\newcommand{\kw}[1]{\textcolor{\promptcolor}{\bfseries #1}}

\usepackage{microtype}

\renewcommand{\paragraph}[1]{\vspace{.4em}\noindent\textbf{#1}}

\definecolor{cvprblue}{rgb}{0.21,0.49,0.74}
\usepackage[breaklinks,colorlinks,allcolors=cvprblue]{hyperref}

\def\confName{CVPR}
\def\confYear{2027}

\title{Minecraft-CoT: Rethinking Reasoning Supervision for Embodied Agents}

\author{Hongbo Jin$^{1,2\ddagger*}$\quad Junfu Pu$^{2\ddagger\dagger}$\quad Zixiang Liu$^{3\ddagger}$\quad Guangzhi Wang$^{2}$\quad Yiran Wang$^{2}$\\
Cheng Cheng$^{2}$\quad Honghao Chen$^{2}$\quad Jiayu Ding$^{1}$\quad Jingqi Tian$^{4}$\quad Ying Shan$^{2}$\\[2pt]
{\small$^{1}$Peking University\quad $^{2}$ARC Lab, Tencent IEG\quad $^{3}$HUST\quad $^{4}$Tsinghua University}\\[2pt]
{\small$^{\ddagger}$Equal contribution.\quad $^{\dagger}$Corresponding author.}\\
{\small$^{*}$Work done during internship at ARC Lab, Tencent IEG.}
}

\begin{document}
\maketitle

\begin{abstract}
Supervising decision-time reasoning in embodied agents faces a fundamental information asymmetry: an offline annotator of a recorded demonstration observes the executed action and its outcome, whereas the acting policy must decide from pre-action context alone. In Minecraft---where agents coordinate first-person visual observations, interface cues, and interaction history over long horizons in a partially observed world---unrestricted retrospective annotation risks teaching rationales that presuppose future outcomes rather than observable decision cues. We present Minecraft-CoT, a framework and dataset that decouple retrospective explanation from decision-time chain-of-thought (CoT) supervision. Minecraft-CoT selects sparse candidate decision points at control transitions, uses a forward teacher pass to draft structured thoughts strictly from pre-action observations and interaction history, restricts hindsight feedback from a reviewer pass to a closed-vocabulary cue category that prompts re-inspection of pre-action evidence, and applies a dedicated verifier pass to check pre-action visual grounding and action compatibility---preserving the original action-only target whenever verification fails. Applying this pipeline to OpenHA demonstrations yields the Minecraft-CoT dataset (199{,}748 trajectories, 5.58M action steps, and 390{,}754 verifier-retained thoughts). Under matched backbone, data, and optimization budgets, MC-CoT-SFT improves All-task success over the action-only TextVLA baseline from 26.2\% to 29.2\% on Embodied tasks and from 9.8\% to 11.4\% on Combat tasks, while online reinforcement learning (MC-CoT-RL vs.\ TextVLA-RL) amplifies these gains from 35.1\% to 44.5\% ($+9.4$ percentage points) on Embodied and from 20.8\% to 29.8\% ($+9.0$ points) on Combat.
\end{abstract}

\section{Introduction}

Minecraft is an open-world, interactive 3D environment in which agents explore, gather resources, craft, and fight from a first-person perspective~\cite{guss2019minerl,fan2022minedojo,wang2023voyager}. It offers a demanding testbed for embodied reasoning: an agent must pursue goals through extended sequences of visual observations and low-level mouse--keyboard controls rather than answer questions about a static scene. Collecting a resource, for example, requires locating it from a partial view, navigating terrain, selecting an appropriate tool, aligning the crosshair, and verifying that the environment responded as intended. Decision-relevant evidence is distributed across the current image, visible heads-up display (HUD) and inventory state, and interaction history, and each action can reveal information that alters the next decision. Despite progress in Minecraft agent learning, how to construct chain-of-thought (CoT) supervision for low-level control remains underexplored: the challenge is to move beyond plausible post-hoc descriptions and ground reasoning strictly in the information available when the agent must choose its next action.

Prior work on Minecraft agents has learned low-level behavior from videos and demonstrations~\cite{baker2022vpt,lifshitz2023steve1} or used language models and memory to plan over experience~\cite{wang2023voyager,wang2023jarvis1,li2025optimus2,cheng2026wise}, while recent unified approaches train on trajectory-level language thoughts or abstract intermediate actions~\cite{wang2024omnijarvis,wang2025openha}. In parallel, CoT prompting~\cite{wei2022cot}, bootstrapped rationale generation~\cite{zelikman2022star,zelikman2024quietstar}, and process supervision~\cite{lightman2023verify,wang2024mathshepherd,zheng2024processbench} have shown that intermediate reasoning steps can support complex language problem solving. Yet reasoning that leads to a static answer differs from reasoning that must guide sequential actions under changing observations. When offline demonstrations are annotated retrospectively, the annotator observes the demonstrated action and subsequent frames that the acting policy will not have at test time. Neither a demonstrated action sequence nor an unconstrained retrospective rationale alone specifies what pre-action evidence a useful thought should capture, how it should link perception to control, or when it should enter a trajectory.

Addressing this design problem requires coordinating what information a thought draws on, how it is structured, and when it is placed. First, an agent deciding whether to mine a block or switch hotbar slots must combine the current view with tool state and interaction history without relying on post-action outcomes. Second, existing representations range from abstract actions to grounded language and motion subgoals~\cite{wang2025openha,zawalski2024ecot}; a compact perception--state--rationale template makes visual and interface claims explicit while omitting irrelevant fields. Third, because consecutive frames often repeat the same low-level control, deliberating only at control transitions concentrates supervision where behavior changes rather than duplicating rationales at every step~\cite{chen2025efficient,li2026denseecot}.

\begin{figure*}[t]
    \centering
    \includegraphics[width=\textwidth]{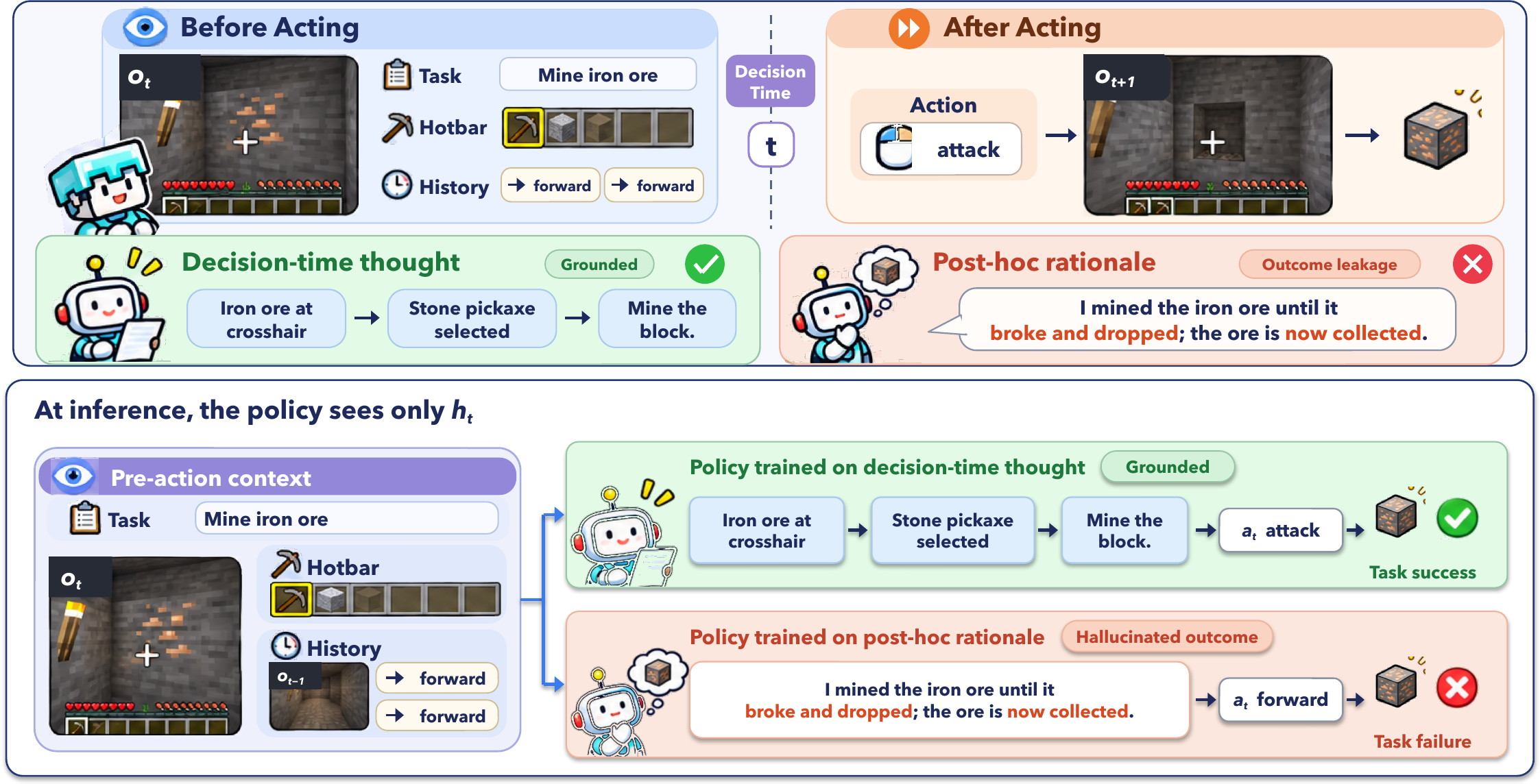}
    \caption{Decision-time thought vs.\ post-hoc rationale (mining iron ore). \emph{Top:} the thought uses only $h_t$; the rationale cites outcomes revealed by $a_t$ and $o_{t+1}$. \emph{Bottom:} at inference the policy sees only $h_t$; post-hoc training makes it claim unseen outcomes (schematic).}\label{fig:posthoc-vs-decision}
\end{figure*}

Supervision quality cannot be judged by textual fluency alone. An explanation of a completed trajectory may sound persuasive because it draws on the executed action or its outcome~\cite{wang2024omnijarvis}, which the acting agent did not know; such post-hoc rationales can be unfaithful to the decision context~\cite{turpin2023unfaithful,lanham2023faithfulness} (Figure~\ref{fig:posthoc-vs-decision}). Conversely, a strictly forward draft may miss a subtle pre-action cue---such as an equipped tool in the hotbar---that motivated the demonstrated control. We therefore evaluate CoT supervision by whether its claims are supported by pre-action evidence (\emph{grounded}), whether its intention matches the demonstrated control (\emph{compatible}), whether its placement is sparse, and whether it improves closed-loop task outcomes.

\begin{figure*}[t]
    \centering
    \includegraphics[width=\textwidth]{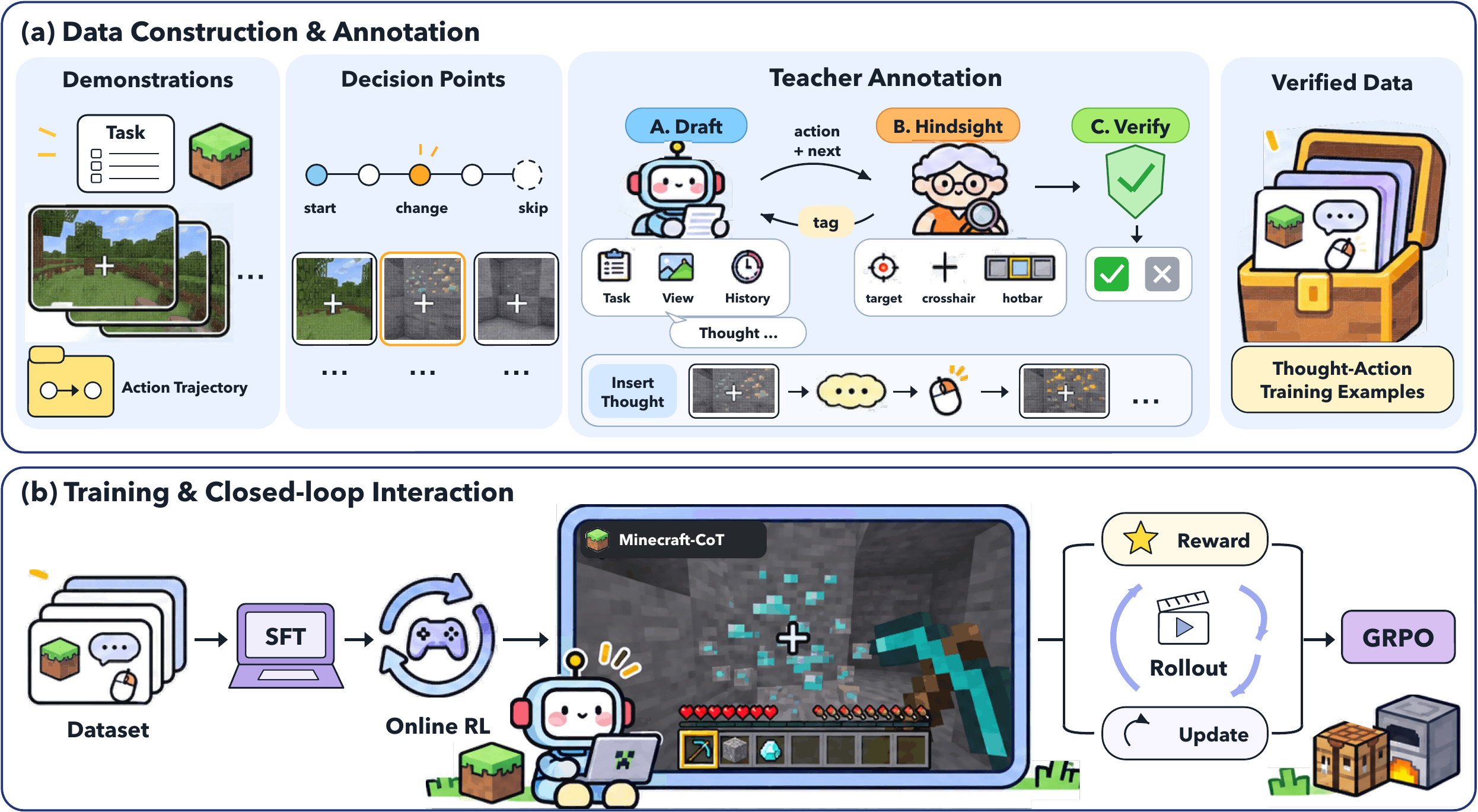}
    \caption{Minecraft-CoT overview. (a)~At sparse decision points (trajectory onset and control changes), pass $A$ drafts a thought from pre-action context $h_t$ alone, pass $B$ sees $a_t$ and $o_{t+1}$ but returns only a cue category, and pass $C$ verifies grounding and action compatibility; accepted thoughts are inserted before $a_t$, while rejected steps stay action-only. (b)~SFT on the verified data, then online RL (GRPO).}\label{fig:minecraft-cot-overview}
\end{figure*}

To make these criteria operational, we introduce \textbf{Minecraft-CoT}, a framework that converts demonstrations into verified decision-time reasoning supervision through three modules and a dedicated verification pass (Figure~\ref{fig:minecraft-cot-overview}). \emph{Decision-Point Selection} identifies sparse candidate sites at trajectory onset and at changes in demonstrated controls rather than before every step. \emph{Grounded Thought Generation} uses a forward teacher pass $A$ that observes the task instruction, pre-action frames, visible interface cues, and prior actions---but not the current action or future outcomes---to draft compact structured thoughts screened by deterministic format and outcome-blacklist checks. \emph{Hindsight-Guided Revision} uses a hindsight-conditioned reviewer pass $B$ to inspect the demonstrated action and next pre-action frame for omitted pre-action cues, returning only a closed-vocabulary cue category to $A$ for re-inspecting its original pre-action context; a dedicated verifier pass $C$ then checks pre-action grounding and action compatibility, reverting rejected steps to action-only targets. Applying this pipeline to the Text Action demonstrations of OpenHA~\cite{wang2025openha} produces the \textbf{Minecraft-CoT dataset} (199{,}748 trajectories, 5.58M action steps, and 390{,}754 verifier-retained thoughts).

We evaluate policies in closed-loop Minecraft tasks across supervised fine-tuning (SFT) and online reinforcement learning (RL) with GRPO~\cite{shao2024deepseekmath}. Under matched backbone, initialization, and training data, MC-CoT-SFT improves success and completion steps over action-only TextVLA, and these gains compound under RL: MC-CoT-RL exceeds TextVLA-RL by $+9.4$ points on Embodied All ($44.5\%$ vs.\ $35.1\%$) and $+9.0$ points on Combat All ($29.8\%$ vs.\ $20.8\%$).

Taken together, this study makes three contributions:
\begin{itemize}\itemsep1pt
    \item \textbf{A component-wise study of decision-time CoT for Minecraft.} We examine how the information boundary, sparse placement, and verification of reasoning supervision shape closed-loop performance across SFT and RL.
    \item \textbf{A decision-time CoT annotation framework.} Minecraft-CoT combines Decision-Point Selection, Grounded Thought Generation, Hindsight-Guided Revision, and Verification to recover omitted pre-action cues via a restricted category channel without leaking future outcomes.
    \item \textbf{The Minecraft-CoT dataset.} We introduce 199{,}748 trajectories (5.58M action steps across 7{,}364 instructions) with 390{,}754 verifier-retained decision-time thoughts aligned with first-person observations and low-level controls; the dataset will be publicly released.
\end{itemize}

\section{Related Work}

\subsection{Minecraft Agents and Reasoning Data}
Minecraft agents have progressed from learning low-level control to planning over extended interactions. MineRL~\cite{guss2019minerl} provides human demonstrations, and MineDojo~\cite{fan2022minedojo} pairs open-ended tasks with internet-scale multimodal knowledge. VPT~\cite{baker2022vpt} learns behavior from gameplay videos labeled by an inverse-dynamics model, while STEVE-1~\cite{lifshitz2023steve1} conditions a video-pretrained policy on text instructions. Voyager~\cite{wang2023voyager} builds an automatic curriculum of reusable code skills, and JARVIS-1~\cite{wang2023jarvis1} augments multimodal planning with episodic memory. More recently, ROCKET-1~\cite{cai2024rocket1} and JARVIS-VLA~\cite{li2025jarvisvla} train vision--language policies for keyboard--mouse interaction, Optimus-2~\cite{li2025optimus2} combines high-level planning with learned control, and WISE~\cite{cheng2026wise} maintains causal event memories for long-horizon tasks. Closer to our setting, OmniJARVIS~\cite{wang2024omnijarvis} trains on Minecraft trajectories annotated with language thoughts synthesized from upcoming behavior and surrounding observations. OpenHA~\cite{wang2025openha} instead places hierarchical intermediate representations between observations and executable controls; its Text Action demonstrations provide the source trajectories for our annotations. Minecraft-CoT examines the information boundary, placement, and verification of decision-time CoT supervision for low-level actions, using hindsight only as a restricted category cue without presenting future outcomes as prior facts.

\subsection{CoT and Process Supervision}
Chain-of-thought prompting~\cite{wei2022cot} elicits intermediate reasoning steps in language tasks. STaR~\cite{zelikman2022star} uses known answers to bootstrap rationales, Quiet-STaR~\cite{zelikman2024quietstar} trains models to emit internal rationales from sequence-level feedback, and process supervision~\cite{lightman2023verify,wang2024mathshepherd,zheng2024processbench} evaluates intermediate steps rather than final answers alone; the faithfulness of a generated rationale further depends on the information available when it is produced~\cite{turpin2023unfaithful,lanham2023faithfulness}. In interactive settings, ReAct~\cite{yao2023react} interleaves language reasoning with actions, and Inner Monologue~\cite{huang2022innermonologue} replans from feedback gathered during embodied execution. VideoEspresso~\cite{han2025videoespresso} constructs multimodal CoT annotations for video question answering, but does not supervise low-level interactive control. Vision--language--action policies such as OpenVLA~\cite{kim2024openvla} map observations and instructions directly to robot actions, whereas ECoT~\cite{zawalski2024ecot} grounds robot reasoning in visual and motion subgoals, VLA-R1~\cite{ye2025vlar1} combines embodied CoT data with reinforcement learning, and DeepThinkVLA~\cite{yin2025deepthinkvla} decouples textual reasoning from action decoding under outcome-based optimization. Related work also studies the density and cost of embodied reasoning: efficient reasoning strategies~\cite{chen2025efficient} reduce explicit thoughts at inference time, whereas dense embodied CoT supervision~\cite{li2026denseecot} annotates most frames in robot trajectories. Extending these lines of work to first-person Minecraft control, we separate pre-action evidence from restricted hindsight revision during label construction and evaluate the resulting policy across closed-loop SFT and RL stages.

\section{Method}\label{sec:method}

\subsection{Task Formulation}
Minecraft trajectories unfold over extended sequences of first-person observations and low-level controls, segmented into training records of up to $T \le 30$ steps. Let $\tau=(g,\{(o_t,a_t)\}_{t=0}^{T-1})$ denote a record consisting of a task instruction $g$, the RGB observation $o_t$ visible immediately before step $t$, and the demonstrated text action $a_t$. We formulate CoT supervision as a selective, demonstration-preserving augmentation of $\tau$: at a verified subset $t \in \mathcal{S}(\tau) \subseteq \{0,\dots,T-1\}$, a concise thought $z_t$ is inserted immediately before $a_t$ to form $(z_t, a_t)$, while steps $t \notin \mathcal{S}(\tau)$ stay action-only ($a_t$) and all observations, actions, and order are preserved verbatim. This separates four stages: selecting candidate decision points $\mathcal{D}(\tau)$, drafting thoughts from pre-action context (teacher pass $A$), revising via a restricted hindsight category cue (reviewer pass $B$), and verifying grounding and compatibility (verifier pass $C$) to obtain $\mathcal{S}(\tau) \subseteq \mathcal{D}(\tau)$.

\subsection{Decision-Point Selection}
Because consecutive Minecraft steps frequently repeat the same low-level control pattern (e.g., sustained movement or mining), annotating every step would largely duplicate the same rationale. We instead use changes in demonstrated controls as an offline proxy for transitions where deliberation may be informative. For each record $\tau$, candidate positions $\mathcal{D}(\tau)$ comprise the initial step $t=0$ and subsequent steps $t>0$ at which the discrete control pattern changes relative to $a_{t-1}$, with a minimum spacing enforced between adjacent candidates so that brief control adjustments are merged. Membership in $\mathcal{D}(\tau)$ specifies only where annotation is attempted; whether a thought is retained in $\mathcal{S}(\tau)$ is determined by generation and verification. Because candidate selection depends on recorded demonstration actions, it is used solely offline to place training labels rather than to trigger thoughts at inference time.

\subsection{Grounded Thought Generation}
To make the link between observation and action explicit, we structure each thought with a compact two- or three-segment template: \emph{perception \(\mid\) [visible state] \(\mid\) next-action rationale}. The first segment identifies visible scene evidence, and the final segment connects that evidence to an immediate control intention. The optional middle segment records decision-relevant interface or equipment state (such as the selected hotbar tool or open GUI elements) and is omitted together with its delimiter when no interface cue is pertinent.

At each candidate step $t \in \mathcal{D}(\tau)$, we assemble the pre-action context $h_t=(g,o_{t-1},o_t,a_{<t})$, omitting the prior pre-action frame $o_{t-1}$ at $t=0$, where $a_{<t}$ is the sequence of prior actions within the record. Teacher pass $A$ receives only $h_t$ and generates an English draft $z_t^{(0)}$ in the template above, without access to the demonstrated action $a_t$ or any future observation $o_{>t}$. When the available evidence does not support a useful thought, $A$ may return an empty string. A deterministic filter discards drafts that violate the two/three-segment template or 45-word limit, or match a blacklist of future-outcome claims (e.g., target death, damage dealt, or task completion). Because a strictly forward draft can still overlook pre-action cues in $h_t$ that motivated $a_t$, we next introduce a restricted revision step.

\subsection{Hindsight-Guided Revision}
To surface omitted pre-action cues without leaking future outcomes, a separate reviewer pass $B$ inspects $A$'s draft $z_t^{(0)}$ and the pre-action context $h_t$ alongside the demonstrated action $a_t$ and, when $t < T-1$, the subsequent step's pre-action frame $o_{t+1}$. Reviewer $B$ is tasked with identifying a task-relevant cue that is already visible in $h_t$ but absent from $z_t^{(0)}$. Although $a_t$ and $o_{t+1}$ help direct this search, $B$ is explicitly instructed never to treat a detail visible only after the action as pre-action evidence.

Rather than passing a retrospective explanation to $A$, $B$ outputs a single discrete label $c_t \in \{\text{\emph{none}}\} \cup \mathcal{V}_{\text{cue}}$ from a closed eight-item vocabulary (\emph{task}, \emph{target}, \emph{crosshair}, \emph{hotbar}, \emph{hud}, \emph{terrain}, \emph{gui}, or \emph{history}). When $c_t \in \mathcal{V}_{\text{cue}}$, $A$ receives only a fixed generic reminder $\phi(c_t)$ (Table~\ref{tab:supp-cues}) to recheck that aspect of $h_t$, producing $z_t^{(1)}$ without receiving $a_t$, $o_{t+1}$, or free-form feedback. If $c_t = \text{\emph{none}}$, $z_t^{(0)}$ is kept unchanged. Because $A$ observes only $h_t$, any detail added in $z_t^{(1)}$ must be recovered from $h_t$; however, since $c_t$ is selected using $(a_t, o_{t+1})$, every surviving candidate $\hat{z}_t$ is checked by a dedicated verification pass.

\subsection{Verification and Supervision Targets}\label{sec:verification}
Following revision and deterministic screening, a dedicated verifier pass $C$ (with a disjoint role prompt and evidence window) evaluates each nonempty candidate $\hat{z}_t$ against $(h_t, a_t)$ on two binary criteria: whether every factual claim is supported by pre-action evidence in $h_t$ (\emph{grounded}), and whether the stated immediate intention matches the executed control $a_t$ (\emph{compatible}). The demonstrated action $a_t$ informs compatibility but is disallowed as evidence for visual or state claims. A thought is retained ($t \in \mathcal{S}(\tau)$, $z_t = \hat{z}_t$) before $a_t$ if and only if both criteria hold; otherwise, the step reverts to $a_t$. Preserving observations, actions, and order yields interleaved thought--action and action-only steps (Figure~\ref{fig:minecraft-cot-overview}a).

\subsection{Policy Training}\label{sec:policy-training}
Both training stages fine-tune the same Qwen3.5 vision--language model, which processes interleaved image--text context and emits actions in text form. MC-CoT-SFT is initialized from a checkpoint obtained by retraining the first two stages of OpenHA with the same training configurations, while replacing the original Qwen2-VL-7B backbone with Qwen3.5-9B~\cite{wang2025openha}. It optimizes autoregressive next-token cross-entropy over the interleaved thought--action and action-only targets. Thought tokens in $z_t$ are weighted at $0.5\times$ the loss weight of action tokens in $a_t$, and a focal mask probabilistically drops consecutively repeated action-only turns within a record so that sparse decision points retain full supervision weight.

To construct the RL training pool, we first estimate task difficulty with MC-CoT-SFT on a diverse suite of Minecraft tasks, using three rollouts per task. We retain tasks with at least one successful and one unsuccessful rollout, and exclude tasks for which all rollouts succeed or all fail. This selection concentrates online training on tasks with mixed outcomes under the initial policy, increasing the likelihood that a GRPO group contains both positive and negative returns and hence a non-zero within-group advantage.

MC-CoT-RL initializes from MC-CoT-SFT and applies Group Relative Policy Optimization (GRPO)~\cite{shao2024deepseekmath} over closed-loop rollouts on this selected task pool for one epoch with a terminal binary completion reward. During rollout, generated thoughts remain in the sliding 29-turn interaction history (each turn pairing its frame with emitted thought and action tokens) that conditions subsequent steps, while only the action segment is executed; for each rollout trajectory, GRPO updates 4 sampled steps where all tokens of a sampled step---both thought and action tokens---share the group-normalized trajectory advantage without separate token-type reweighting. Table~\ref{tab:minecraft-training-config} summarizes the optimization hyperparameters for both stages; the verbatim prompts for $A$, $B$, and $C$ are provided in Appendix~\ref{app:prompts}, and the closed cue vocabulary is listed in Appendix~\ref{app:annotation-protocol}.

\begin{table*}[t]
\centering
\caption{Training configurations for MC-CoT-SFT and MC-CoT-RL. Matched action-only baselines (TextVLA and TextVLA-RL) share the identical backbone, training split, task pool, and optimization schedule, differing only in omitting thought supervision targets during SFT.}
\label{tab:minecraft-training-config}
\begin{tabular}{@{}>{\raggedright\arraybackslash}p{0.19\textwidth}>{\raggedright\arraybackslash}p{0.35\textwidth}>{\raggedright\arraybackslash}p{0.37\textwidth}@{}}
\toprule
 & Stage 1: SFT & Stage 2: Online GRPO \\
\midrule
Initialization & VLA backbone pretrained through the first two OpenHA training stages & Corresponding Stage-1 SFT policy \\
Training data & 199{,}748 demonstration records (116{,}743 CoT-annotated + 83{,}005 action-only replay; 5{,}576{,}407 action steps) & Selected online Minecraft training tasks with terminal completion reward \\
Learning rate & $1\times 10^{-6}$ & $1\times 10^{-6}$ \\
Training budget & 1 epoch & 1 epoch over the selected RL task pool \\
Batch / sampling & Per-device batch size 1; gradient accumulation 8 & 8 groups $\times$ 8 episodes per update; 4 sampled steps per trajectory \\
Context length & 19{,}456 tokens & Sliding window of 29 prior turns (frames, thoughts, actions) \\
\bottomrule
\end{tabular}
\end{table*}

\section{Minecraft-CoT Dataset}\label{sec:dataset}

\subsection{Dataset Overview}
We construct the Minecraft-CoT dataset from the Minecraft Text Action demonstrations of OpenHA~\cite{wang2025openha}. Filtering 15{,}390 no-op trajectories from 215{,}138 raw source chunks yields 199{,}748 records (5{,}576{,}407 action steps across 7{,}364 task instructions), chunked at up to 30 steps. Of these, 116{,}743 records (3{,}257{,}002 steps) undergo the $A \to B \to A \to C$ pipeline of Section~\ref{sec:method}, producing 390{,}754 verifier-retained thoughts placed before their corresponding actions, while 83{,}005 records (2{,}319{,}405 steps; 41.6\% of records) are retained as unannotated action-only replay records to preserve exposure to the unmodified demonstration distribution. Across all records, pre-action observations, controls, and step order are preserved identically.

\subsection{Composition and Characteristics}
\begin{figure*}[t]
    \centering
    % Figure 3: Dataset composition and thought-placement distributions (pgfplots, vector).
% Data: full corpus, 199,748 records = 212 annotated + 151 replay shards.
\begin{tikzpicture}
\begin{groupplot}[
  group style={group size=2 by 2, horizontal sep=18mm, vertical sep=16mm,
               group name=fig3},
  width=0.42\textwidth, height=3.15cm,
  ybar,
  axis lines*=left,
  tick label style={font=\fontsize{7}{8}\selectfont, /pgf/number format/fixed},
  label style={font=\fontsize{7.5}{8.5}\selectfont},
  title style={font=\scriptsize\bfseries, yshift=-1ex},
]
% ---------- (a) instruction first-word proxy families ----------
\nextgroupplot[title={(a) Task families (\%)},
  symbolic y coords={Other, Craft/make, Combat, Gather/break},
  xbar, xmin=0, xmax=62, ytick=data, point meta=x,
  yticklabel style={font=\fontsize{7}{8}\selectfont},
  enlarge y limits=0.18,
  axis y line*=left, axis x line*=bottom, bar width=6pt, xtick={0,20,40},
  nodes near coords={\pgfmathprintnumber\pgfplotspointmeta\%},
  every node near coord/.append style={anchor=west, font=\fontsize{7}{8}\selectfont, xshift=1pt}]
\addplot[fill=mcBar!85, draw=mcBar!50!black] coordinates {
  (48.3,Gather/break) (9.6,Combat) (9.6,Craft/make) (32.6,Other)};

% ---------- (b) record length with 30-step cap ----------
\nextgroupplot[title={(b) Record length (\%)},
  symbolic x coords={Below cap,At cap}, xtick={Below cap,At cap}, xticklabels={$<30$,30},
  ymin=0, ymax=100, ytick={0,50,100}, enlarge x limits=0.5,
  bar width=16pt, bar shift=0pt, xlabel={steps per record}]
\addplot[fill=mcBar!85, draw=mcBar!50!black, nodes near coords={13.5\%},
  every node near coord/.append style={anchor=south, font=\fontsize{7}{8}\selectfont}] coordinates {(Below cap,13.5)};
\addplot[fill=mcHi, draw=mcHi!50!black, nodes near coords={86.5\%},
  every node near coord/.append style={anchor=south, font=\fontsize{7}{8}\selectfont}] coordinates {(At cap,86.5)};

% ---------- (c) thoughts per record ----------
\nextgroupplot[title={(c) Thoughts / record (\%)},
  xmin=-0.7, xmax=10.7, ymin=0, ymax=55,
  xtick={0,2,4,6,8,10}, ytick={0,20,40},
  bar width=4.0pt, bar shift=0pt, xlabel={retained thoughts}]
\addplot[fill=mcHi, draw=mcHi!50!black, nodes near coords={44.1\%},
  every node near coord/.append style={anchor=south, font=\fontsize{7}{8}\selectfont, xshift=3pt}] coordinates {(0,44.1)};
\addplot[fill=mcBar!85, draw=mcBar!50!black] coordinates {
  (1,10.31)(2,7.64)(3,11.47)(4,9.58)(5,8.42)(6,5.17)(7,2.45)(8,0.72)
  (9,0.13)(10,0.01)};

% ---------- (d) relative thought position ----------
\nextgroupplot[title={(d) Position decile (\%)},
  xmin=0.3, xmax=10.7, ymin=0, ymax=35,
  xtick={1,3,5,7,10}, ytick={0,10,20,30},
  bar width=4.0pt, bar shift=0pt, xlabel={record decile}]
\addplot[fill=mcHi, draw=mcHi!50!black, nodes near coords={28.4\%},
  every node near coord/.append style={anchor=south, font=\fontsize{7}{8}\selectfont, xshift=6pt}] coordinates {(1,28.44)};
\addplot[fill=mcBar!85, draw=mcBar!50!black] coordinates {
  (2,8.52)(3,7.75)(4,7.80)(5,7.78)(6,7.80)(7,7.84)(8,7.92)(9,8.02)(10,8.14)};
\end{groupplot}
\end{tikzpicture}
    \caption{Composition and thought placement in the full Minecraft-CoT corpus. (a)~Instruction-leading-verb groups. (b)~Record lengths relative to the 30-step cap. (c)~Retained thoughts per record; zero counts include action-only replay records and annotated records with no retained thoughts. (d)~Within-record position deciles of retained thoughts.}\label{fig:dataset-distributions}
\end{figure*}
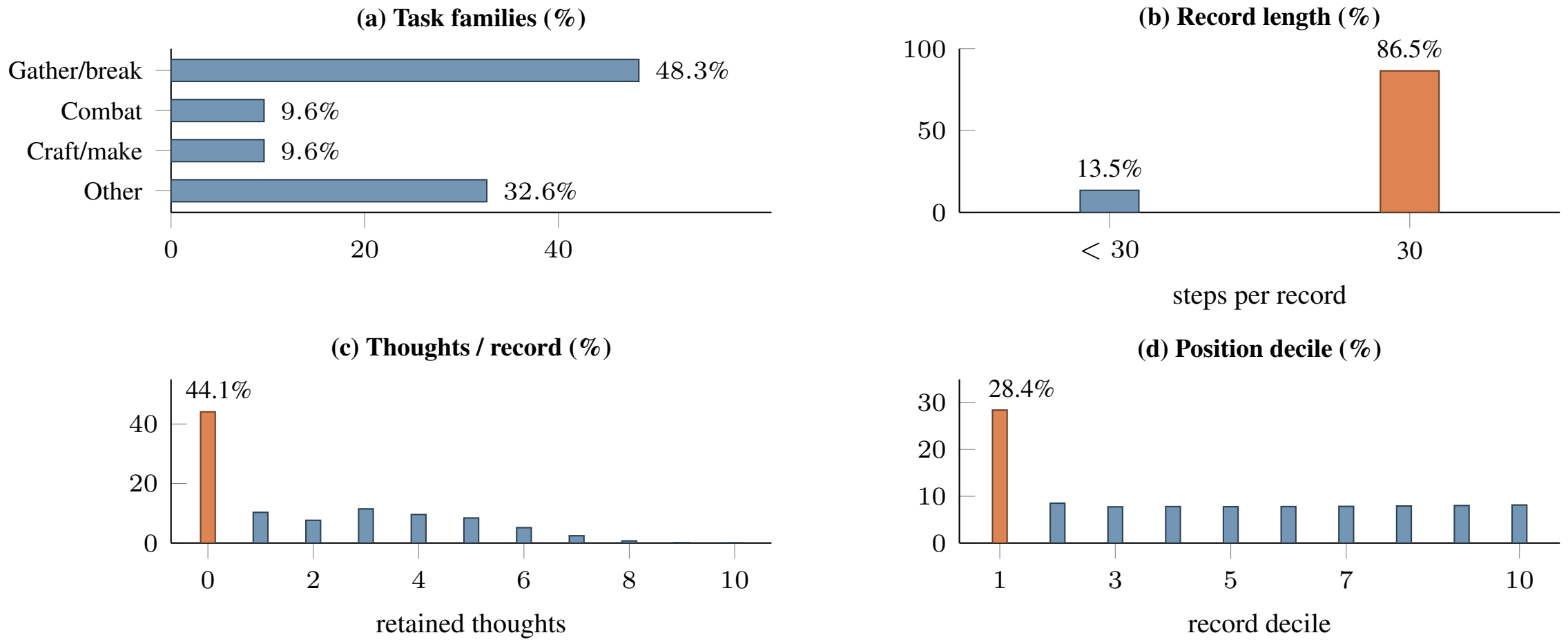

Table~\ref{tab:dataset-stats} and Figure~\ref{fig:dataset-distributions} report corpus-level statistics and distributions for the full 199{,}748-record Minecraft-CoT dataset. Following the same definition as Table~\ref{tab:mc-cot-ablation}, thought density counts retained thoughts per 100 demonstrated action steps. Across all 5{,}576{,}407 action steps in the full corpus (including action-only replay steps in the denominator), the overall density is $7.0$ thoughts per 100 actions; within the 116{,}743 annotated records (3{,}257{,}002 action steps), the density is $12.0$ thoughts per 100 actions, with a median thought length of 23 words. Grouping task instructions by their leading verb (Figure~\ref{fig:dataset-distributions}(a)) shows that gather/break commands account for 48.3\% of records, followed by other imperatives (32.6\%), craft/make (9.6\%), and combat (9.6\%), while 86.5\% of records reach the 30-step chunk cap (Figure~\ref{fig:dataset-distributions}(b)). Thought counts vary across records (Figure~\ref{fig:dataset-distributions}(c)): 44.1\% of records contain zero thoughts---combining the 83{,}005 action-only replay records (41.6\%) and 5{,}088 annotated records (2.5\%) in which all candidate thoughts were rejected---whereas 28.4\% of all retained thoughts occur within the first position decile of a record (Figure~\ref{fig:dataset-distributions}(d)), reflecting initial task orientation at $t=0$ followed by sparse deliberation at control changes (7.8--8.5\% per remaining decile).

\subsection{Annotation Quality}\label{sec:dataset:quality}
We evaluate annotation quality at two levels: stage-wise filtering across the annotation funnel and independent semantic auditing of retained thoughts.

The annotation pipeline defines a quantitative filtering funnel over candidate thoughts. Across the 3{,}257{,}002 action steps of the annotated corpus, Reviewer $B$ flags an omitted cue category at 234{,}961 steps (7.2\%); after revision and deterministic format screening, 601{,}963 nonempty candidates reach Verifier $C$, which accepts the 390{,}754 verified thoughts of Table~\ref{tab:dataset-stats} (64.9\%) and rejects the remainder. The verification stage of Section~\ref{sec:verification} thus rejects 35.1\% of the format-valid candidates rather than acting as a format-only pass.

Because acceptance by $C$ is part of the construction pipeline, it does not provide an external measure of semantic quality. We therefore conduct an independent audit of 1{,}000 retained thoughts sampled from the dataset, stratified by task group and relative trajectory position and evaluated by reviewers independent of the annotation pipeline. For each sampled thought, auditors judge whether every factual claim is supported by pre-action evidence, whether the thought presupposes an outcome visible only after the action, and whether its stated intent is compatible with the demonstrated control. The audit results are reported in Appendix~\ref{app:annotation-audit}.

\section{Experiments}\label{sec:experiments}

\subsection{Evaluation Protocol}
\paragraph{Environment and benchmark.}
Our evaluation follows the OpenHA benchmark protocol~\cite{wang2025openha} in Minecraft 1.16.5, using first-person RGB observations at $360\times640$ resolution and low-level mouse and keyboard controls. Embodied tasks evaluate navigation, resource collection, and physical interaction, whereas Combat tasks evaluate encounters with hostile mobs. Following the standard protocol, evaluation episodes use world seeds and spawn locations disjoint from those seen during training.

\begin{table}[!tb]
\centering
\caption{Statistics of the full Minecraft-CoT dataset.}
\label{tab:dataset-stats}
\small
\begin{tabular}{@{}lr@{}}
\toprule
Trajectories (records) & 199{,}748 \\
Demonstrated action steps & 5{,}576{,}407 \\
Unique task instructions & 7{,}364 \\
CoT-annotated records / steps & 116{,}743 / 3.26M \\
Action-only replay records / steps & 83{,}005 / 2.32M \\
Retained verified thoughts & 390{,}754 \\
Thought density, full corpus (/100 actions) & 7.0 \\
Thought density, annotated (/100 actions) & 12.0 \\
Median trajectory length (steps) & 30 \\
Trajectories with no thoughts (\%) & 44.1 \\
Median thought length (words) & 23 \\
\bottomrule
\end{tabular}
\end{table}

% Previously published methods and independently evaluated TextVLA/MC-CoT results.
\providecommand{\oasr}[2]{#1$^{\pm #2}$}

\begin{table*}[t]
\centering
\small
\setlength{\tabcolsep}{5pt}
\renewcommand{\arraystretch}{0.96}
\caption{Closed-loop performance on Embodied and Combat tasks. TextVLA and TextVLA-RL are matched action-only SFT and RL controls evaluated under the same setup as MC-CoT-SFT and MC-CoT-RL; results for prior methods are reported from~\cite{wang2025openha}. Steps ($\downarrow$) denote mean steps to completion over successful episodes within a 400-step horizon; Mini and All ($\uparrow$) report per-task success rates ($\text{mean}^{\pm\text{std}}$, \%).}
\label{tab:main-results}
\begin{tabular*}{\textwidth}{@{\extracolsep{\fill}}lllcccccc@{}}
\toprule
 & Action & & \multicolumn{3}{c}{Embodied tasks} & \multicolumn{3}{c}{Combat tasks} \\
\cmidrule(lr){4-6}\cmidrule(lr){7-9}
Model & representation & Inference & Steps $\downarrow$ & Mini (\%) $\uparrow$ & All (\%) $\uparrow$ & Steps $\downarrow$ & Mini (\%) $\uparrow$ & All (\%) $\uparrow$ \\
\midrule
\multicolumn{9}{@{}l}{\emph{Previous methods}} \\
VPT & -- & End-to-end & 377 & \oasr{10.1}{3.6} & \oasr{6.0}{11.4} & 396 & \oasr{3.6}{7.7} & \oasr{3.6}{7.7} \\
STEVE-1 & -- & End-to-end & 384 & \oasr{8.4}{3.0} & \oasr{8.0}{17.0} & 395 & \oasr{4.9}{1.8} & \oasr{3.9}{12.0} \\
ROCKET-1 & -- & Workflow & 392 & \oasr{19.2}{6.1} & \oasr{18.9}{24.3} & 320 & \oasr{29.8}{9.0} & \oasr{27.9}{29.3} \\
JARVIS-VLA & -- & End-to-end & 305 & \oasr{31.0}{12.7} & \oasr{30.0}{35.4} & 352 & \oasr{18.3}{5.2} & \oasr{18.5}{22.7} \\
OpenHA & Text & End-to-end & 287 & \oasr{37.0}{15.9} & \oasr{30.1}{13.9} & 316 & \oasr{40.0}{19.6} & \oasr{31.9}{13.7} \\
\multicolumn{9}{@{}l}{\emph{VLM-based hierarchical agents}} \\
LatentHA & Latent & Hierarchical & 363 & \oasr{27.3}{37.4} & \oasr{24.4}{31.1} & 371 & \oasr{8.2}{15.6} & \oasr{8.5}{17.9} \\
MotionHA & Motion & Hierarchical & 336 & \oasr{31.6}{10.1} & \oasr{27.4}{35.2} & 392 & \oasr{9.1}{3.9} & \oasr{4.3}{10.8} \\
GroundingHA & Grounding & Hierarchical & 290 & \oasr{39.7}{13.7} & \oasr{37.1}{38.5} & 346 & \oasr{28.2}{6.2} & \oasr{26.5}{23.4} \\
SkillHA & Skill & Hierarchical & 365 & \oasr{13.8}{7.7} & \oasr{11.3}{14.5} & 393 & \oasr{3.4}{0.8} & \oasr{6.5}{9.3} \\
\midrule
\multicolumn{9}{@{}l}{\textbf{Baselines}} \\
TextVLA & Text & End-to-end & 324 & \oasr{22.1}{8.6} & \oasr{26.2}{15.7} & 320 & \oasr{26.4}{10.3} & \oasr{9.8}{6.3} \\
TextVLA-RL & Text & End-to-end & 330 & \oasr{29.5}{7.8} & \oasr{35.1}{11.0} & 326 & \oasr{31.8}{9.3} & \oasr{20.8}{6.3} \\
\midrule
\multicolumn{9}{@{}l}{\textbf{Our models}} \\
MC-CoT-SFT & Text & End-to-end & 285 & \oasr{25.6}{4.5} & \oasr{29.2}{11.2} & 294 & \oasr{29.5}{6.4} & \oasr{11.4}{7.0} \\
MC-CoT-RL & Text & End-to-end & 247 & \oasr{40.2}{7.2} & \oasr{44.5}{6.8} & 272 & \oasr{41.7}{5.9} & \oasr{29.8}{6.3} \\
\bottomrule
\end{tabular*}
\end{table*}

% SFT-stage diagnostic component ablations.
\begin{table*}[t]
\centering
\small
\setlength{\tabcolsep}{6pt}
\renewcommand{\arraystretch}{1.0}
\caption{SFT-stage diagnostic ablations trained on the complete training set (Table~\ref{tab:dataset-stats}). $A$: forward teacher pass; $B$: restricted-category hindsight reviewer pass; $C$: grounding and action-compatibility verifier pass (deterministic format screening remains active when $C$ is omitted); $\checkmark^{\dagger}$: free-form post-hoc rationalization with unrestricted hindsight; Sel.: candidate step selection via control changes (CC) or uniform random sampling at a matched candidate budget (Rand). Thought density is reported per 100 supervised actions under the shared ablation annotation configuration; Mini and All report per-task success rates ($\text{mean}^{\pm\text{std}}$, \%).}
\label{tab:mc-cot-ablation}
\begin{tabular*}{\textwidth}{@{\extracolsep{\fill}}lccc c c cc cc@{}}
\toprule
& \multicolumn{3}{c}{Components} & & \multicolumn{1}{c}{Thoughts /} & \multicolumn{2}{c}{Embodied (\%)} & \multicolumn{2}{c}{Combat (\%)} \\
\cmidrule(lr){2-4}\cmidrule(lr){6-6}\cmidrule(lr){7-8}\cmidrule(lr){9-10}
Variant & $A$ & $B$ & $C$ & Sel. & 100 actions & Mini $\uparrow$ & All $\uparrow$ & Mini $\uparrow$ & All $\uparrow$ \\
\midrule
Action-only (TextVLA) & -- & -- & -- & -- & 0 & $22.1^{\pm 8.6}$ & $26.2^{\pm 15.7}$ & $26.4^{\pm 10.3}$ & $9.8^{\pm 6.3}$ \\
$A$ + $C$ & $\checkmark$ & -- & $\checkmark$ & CC & 7.5 & $24.6^{\pm 4.7}$ & $27.0^{\pm 10.7}$ & $28.4^{\pm 6.5}$ & $9.9^{\pm 7.3}$ \\
Post-hoc rationalization & $\checkmark^{\dagger}$ & -- & $\checkmark$ & CC & 6.6 & $22.8^{\pm 7.6}$ & $25.2^{\pm 14.1}$ & $26.8^{\pm 9.4}$ & $9.4^{\pm 6.6}$ \\
$A$ + $B$ (no $C$) & $\checkmark$ & $\checkmark$ & -- & CC & 15.2 & $24.1^{\pm 6.4}$ & $27.5^{\pm 12.9}$ & $28.0^{\pm 8.2}$ & $10.2^{\pm 7.2}$ \\
Random step selection & $\checkmark$ & $\checkmark$ & $\checkmark$ & Rand & 10.0 & $24.3^{\pm 5.8}$ & $27.9^{\pm 12.2}$ & $28.6^{\pm 7.5}$ & $10.5^{\pm 7.0}$ \\
\midrule
$A$ + $B$ + $C$ (full) & $\checkmark$ & $\checkmark$ & $\checkmark$ & CC & 8.4 & $25.6^{\pm 4.5}$ & $29.2^{\pm 11.2}$ & $29.5^{\pm 6.4}$ & $11.4^{\pm 7.0}$ \\
\bottomrule
\end{tabular*}
\end{table*}

\paragraph{All-task and Mini evaluations.}
In the All setting, each agent is evaluated on every Embodied and Combat task in the benchmark across at least three independent runs with distinct world seeds per task. In the Mini setting, we select ten tasks from each of the Embodied and Combat groups, yielding 20 non-GUI tasks in total and spanning easy, medium, and hard difficulty tiers; each task is evaluated over ten independent runs.

\paragraph{Baselines.}
TextVLA serves as our matched action-only SFT control: it shares the same Qwen3.5 backbone, the same initialization from the first two OpenHA training stages, the same 199{,}748 demonstration records prior to thought annotation, the same focal mask, and the same optimization schedule as MC-CoT-SFT (Table~\ref{tab:minecraft-training-config}), differing only in stripping all thought targets $z_t$ so that every step is supervised on $a_t$ alone. TextVLA-RL applies the online GRPO stage of Section~\ref{sec:policy-training} to TextVLA using the identical selected training pool, terminal reward, and one-epoch training schedule as MC-CoT-RL. Consequently, the SFT comparison isolates the effect of sparse thought supervision during imitation learning, whereas the RL comparison measures how online RL amplifies each of the two SFT initializations.

\paragraph{Metrics and inference.}
An episode succeeds if the task is completed within the 400-step budget of the OpenHA protocol. Success rates are averaged over tasks within each group and setting; completion steps are averaged over successful episodes only and, because models succeed on different episode subsets, serve as a descriptive measure. At inference, each policy conditions on the last 29 interaction turns and samples at temperature 0.8 with top-$p$ 0.99. The policy itself decides whether to emit a thought before each action; generated thoughts remain in the history but are never executed as controls.

\subsection{Main Results}
Table~\ref{tab:main-results} compares MC-CoT-SFT with TextVLA and MC-CoT-RL with TextVLA-RL across Embodied and Combat tasks, alongside previously published Minecraft agents~\cite{baker2022vpt,lifshitz2023steve1,cai2024rocket1,li2025jarvisvla,wang2025openha}.

\paragraph{Supervised fine-tuning.}
MC-CoT-SFT achieves directionally higher mean success than TextVLA across both task groups and splits. On All, mean success increases from 26.2\% to 29.2\% on Embodied ($+3.0$ percentage points) and from 9.8\% to 11.4\% on Combat ($+1.6$ points); on Mini, the gains are $+3.5$ points ($22.1\% \to 25.6\%$) and $+3.1$ points ($26.4\% \to 29.5\%$). Mean completion steps over successful episodes decrease from 324 to 285 on Embodied and from 320 to 294 on Combat.

\paragraph{Reinforcement learning.}
MC-CoT-RL yields substantially larger improvements over TextVLA-RL in both task groups. On All, success rises from 35.1\% to 44.5\% on Embodied ($+9.4$ percentage points) and from 20.8\% to 29.8\% on Combat ($+9.0$ points); on Mini, MC-CoT-RL gains $+10.7$ points ($40.2\%$ vs.\ $29.5\%$) and $+9.9$ points ($41.7\%$ vs.\ $31.8\%$). Mean completion steps over successful episodes drop from 330 to 247 on Embodied and from 326 to 272 on Combat.

\paragraph{Stage interaction and comparison with prior agents.}
Under the identical selected pool and update budget, GRPO yields substantially larger All-task gains when initialized from MC-CoT-SFT than from TextVLA (Table~\ref{tab:rl-generalization}). Thus, the benefit of decision-time thought supervision is not confined to imitation learning, but compounds substantially under outcome-based RL. Relative to prior end-to-end and hierarchical agents in Table~\ref{tab:main-results}, MC-CoT-RL achieves the highest Embodied success on both Mini ($40.2\%$) and All ($44.5\%$) and the highest Combat Mini success ($41.7\%$) with a single flat policy, while OpenHA retains the highest Combat All success ($31.9\%$).

\subsection{Ablation Study}\label{sec:ablation}
Table~\ref{tab:mc-cot-ablation} reports SFT-stage ablations against the action-only TextVLA reference. Comparing the full pipeline ($A$+$B$+$C$) with $A$+$C$ and with $A$+$B$ tests the contributions of Reviewer $B$'s category cue and Verifier $C$, respectively. The post-hoc variant ($\checkmark^{\dagger}$) shares verifier $C$ with $A$+$C$ but differs in both information access and expression format, so this comparison contrasts two annotation designs rather than isolating hindsight access alone. Random step selection tests whether anchoring candidates to control transitions matters beyond thought content and quantity.

Empirically, forward drafting with verification alone ($A$+$C$, $7.5$ thoughts per 100 actions) improves Mini success over TextVLA ($24.6\%$ vs.\ $22.1\%$ on Embodied; $28.4\%$ vs.\ $26.4\%$ on Combat) while leaving All-task success close to the baseline ($27.0\%$ vs.\ $26.2\%$ and $9.9\%$ vs.\ $9.8\%$). Incorporating Reviewer $B$'s category cue ($A$+$B$+$C$) raises retained density from $7.5$ to $8.4$ and lifts All-task success to $29.2\%$ on Embodied and $11.4\%$ on Combat, achieving the highest mean across all four columns. Removing Verifier $C$ ($A$+$B$, no $C$) retains nearly twice as many thoughts ($15.2$ per 100 actions) yet underperforms the full pipeline on all four columns; because omitting $C$ alters candidate quality and retained quantity simultaneously, this shows that unfiltered thought volume does not substitute for verification. Unrestricted post-hoc rationalization under Verifier $C$ retains fewer thoughts ($6.6$) and remains within one point of the action-only baseline across all four splits. Finally, random step selection at a matched candidate budget retains $10.0$ thoughts per 100 actions and falls below the control-change pipeline on all four columns, confirming the benefit of placing candidates at control transitions.

\subsection{Generalization Beyond the RL Rollout Pool}\label{sec:rl-generalization}
\begin{table}[!ht]
\centering
\small
\setlength{\tabcolsep}{7pt}
\caption{RL gains over matched SFT initializations (pp). Pool-out: tasks excluded from RL rollouts.}
\label{tab:rl-generalization}
\begin{tabular}{@{}lcccc@{}}
\toprule
 & \multicolumn{2}{c}{Embodied $\uparrow$} & \multicolumn{2}{c}{Combat $\uparrow$} \\
\cmidrule(lr){2-3}\cmidrule(lr){4-5}
RL policy & Pool-out & All & Pool-out & All \\
\midrule
TextVLA-RL & $+6.1$ & $+8.9$ & $+9.3$ & $+11.0$ \\
MC-CoT-RL & $+11.3$ & $+15.3$ & $+15.8$ & $+18.4$ \\
\bottomrule
\end{tabular}
\end{table}

Online RL is performed on a selected subset of tasks (Section~\ref{sec:policy-training}). To examine how its benefits extend beyond this rollout pool, Table~\ref{tab:rl-generalization} reports the improvement of each RL policy over its own SFT initialization on pool-out tasks, which are excluded from online RL rollouts, together with the corresponding All-task gains. Both RL policies achieve consistent pool-out improvements on Embodied and Combat, showing that the benefits of online RL transfer to tasks not encountered during RL training. Moreover, MC-CoT-RL retains a clear advantage on pool-out tasks, exceeding TextVLA-RL by $5.2$ and $6.5$ points on Embodied and Combat, closely matching its All-task margins of $6.4$ and $7.4$ points. These results indicate that thought-supervised initialization amplifies online RL in a way that transfers broadly beyond the tasks used for optimization.

\section{Conclusion}
We studied how to ground reasoning supervision in the decision-time observations of an embodied Minecraft agent under the information asymmetry between offline annotators and acting policies. Minecraft-CoT places candidate thoughts at sparse control transitions, uses hindsight only via a restricted category channel to revisit pre-action evidence, and verifies grounding and compatibility while keeping rejected steps action-only. Using this pipeline, we built the Minecraft-CoT dataset across 199{,}748 trajectories (5.58M action steps) with 390{,}754 verified thoughts. Closed-loop evaluations show that this supervision improves SFT policies over matched action-only controls and compounds under online RL ($+9.4$/$+9.0$ points on Embodied/Combat All).
{
    \small
    \bibliographystyle{ieeenat_fullname}
    \bibliography{main}
}

%%%%%%%%% APPENDIX (supplementary material, merged for the arXiv version)
% Appendix numbering: tables/figures keep the S prefix, with counters reset,
% as in the standalone supplementary of the submission version.
\appendix
\raggedbottom
\setcounter{table}{0}
\setcounter{figure}{0}
\renewcommand{\thetable}{S\arabic{table}}
\renewcommand{\thefigure}{S\arabic{figure}}

\section*{Supplementary Material}
\pdfbookmark[1]{Supplementary Material}{sec:supplementary}

\section{Implementation Details}
\subsection{Annotation Prompts}\label{app:prompts}
We reproduce the system prompts of the three annotation roles verbatim below; line breaks are added for typesetting only. Each box also summarizes the evidence window and output schema of the role, as detailed in Appendix~\ref{app:annotation-protocol}.

\begin{promptbox}{mcA}{{\boldmath$A$}}{Teacher}{drafts the thought}
\promptfield{Input}$h_t=(g,o_{t-1},o_t,a_{<t})$; plus the reminder $\phi(c_t)$ in the revision pass.
\promptfield{Output}\promptschema{\{"thought":"..."\}}
\tcblower
{\normalfont\footnotesize\textcolor{\promptcolor}{\scshape\bfseries System prompt}}\par\vspace{2pt}
Write a short English Thought \kw{BEFORE} the next action in Minecraft. You have the task, at most two pre-action frames, and actions strictly \kw{BEFORE} this step. You do \kw{NOT} know the current demonstration action or the outcome. Reply with JSON: \{"thought":"<perception> | <state> | <next-action reason>"\}. Perception must describe visible evidence. State describes a visible, relevant HUD/item condition; if not relevant, \kw{OMIT} the state segment (two segments then). The last segment states an action intention grounded in preceding evidence. Never assert a future hit, damage, death, inventory change or task success. Do not invent an item or target. At most 45 whitespace-separated words total. When evidence does not support any useful Thought, return \{"thought":""\}.
\end{promptbox}

\begin{promptbox}{mcB}{{\boldmath$B$}}{Reviewer}{checks for omitted pre-action cues}
\promptfield{Input}$h_t$, draft $z_t^{(0)}$, action $a_t$, and $o_{t+1}$ when $t<T-1$.
\promptfield{Output}\promptschema{\{"cue":"..."\}} with $c_t\in\{\text{\emph{none}}\}\cup\mathcal{V}_{\text{cue}}$
\tcblower
{\normalfont\footnotesize\textcolor{\promptcolor}{\scshape\bfseries System prompt}}\par\vspace{2pt}
You are a separate offline reviewer. You may see the demonstrated current action and the next pre-action frame. Compare A's draft with the pre-action evidence. Choose \kw{ONE} category when a relevant cue already visible \kw{BEFORE} the action was omitted and checking it could improve the draft. For example, if A omitted a visible selected tool relevant to the task, choose "hotbar" even when the planned action sounds plausible. If no task-relevant cue was omitted, choose "none". Never infer a cue from later frames alone. Return \kw{ONLY} one JSON object with one field: \{"cue":"none"\} or \{"cue":"task|\allowbreak target|\allowbreak crosshair|\allowbreak hotbar|\allowbreak hud|\allowbreak terrain|\allowbreak gui|\allowbreak history"\}. These labels refer \kw{ONLY} to the supplied task, previous actions or frames through the target step. Do not include prose, current action, outcomes or future details.
\end{promptbox}

\begin{promptbox}{mcC}{{\boldmath$C$}}{Verifier}{checks grounding and compatibility}
\promptfield{Input}$h_t$, candidate $\hat{z}_t$, action $a_t$; a magnified crop of $o_t$ when $c_t=$ \emph{gui}.
\promptfield{Output}\promptschema{\{"grounded":bool,"compatible":bool\}}
\tcblower
{\normalfont\footnotesize\textcolor{\promptcolor}{\scshape\bfseries System prompt}}\par\vspace{2pt}
Independently check a proposed Minecraft Thought against the task, the pre-action images, and the unchanged demonstrated action at \kw{THIS} step. Check every factual clause separately: visible object identity and location, selected tool, inventory count, GUI label, recipe, and claimed past event. If any claimed detail is absent, illegible, contradicted by the images, or inferred solely from the demonstrated action, grounded=false. Past events must be supported by the supplied pre-action evidence or action history; do not treat a future observation or outcome as prior evidence. For compatible, compare the stated immediate intention with the controls actually executed at this step. Camera rotation, movement, key presses, GUI clicks, and no-op are different actions. Do not excuse a mismatch because the suggested action might be useful later. Reject a suggested crafting station, tool, or interaction that cannot accomplish the task; navigation toward the task need not already finish it. The action is \kw{NOT} proof of a visual claim. If uncertain, reject. Reply with exactly \{"grounded":true/false,"compatible":true/false\}; do not rewrite.
\end{promptbox}

\subsection{Annotation Pipeline Details}\label{app:annotation-protocol}
All three annotation roles---Teacher $A$, Reviewer $B$, and Verifier $C$---are instantiated with Gemini-4-argon as separate, independent calls, differing only in their role prompts and strictly separated input evidence windows. Each call receives the pre-action context $h_t=(g,o_{t-1},o_t,a_{<t})$, where the task instruction $g$, the target step index $t$, and the full action history $a_{<t}$ of the record are given as text, and the pre-action frames $o_{t-1}$ and $o_t$ ($o_0$ alone at $t=0$) are given as images.

\paragraph{Evidence windows.}
Table~\ref{tab:supp-evidence} lists the additional evidence available to each call. Teacher $A$ never receives the demonstrated action $a_t$ or any frame after $o_t$, in either the drafting or the revision pass. The demonstrated action reaches only Reviewer $B$, whose output is restricted to a single cue label, and Verifier $C$, which uses it solely to judge compatibility. When $c_t=$ \emph{gui}, $C$ additionally receives a magnified crop of $o_t$, covering the central region of the frame (23--76\% of its width and 16--78\% of its height) upsampled $2\times$, so that interface labels, slots, and item counts are legible.

\begin{table}[!ht]
\centering
\caption{Evidence available to each annotation call beyond the pre-action context $h_t$, which every call receives.}
\label{tab:supp-evidence}
\footnotesize
\setlength{\tabcolsep}{4.5pt}
\newcommand{\yes}{\checkmark}
\newcommand{\no}{\textcolor{mcMut}{--}}
\begin{tabular}{@{}lcccccc@{}}
\toprule
Call & $z_t^{(0)}$ & $\phi(c_t)$ & $\hat{z}_t$ & $a_t$ & $o_{t+1}$ & GUI crop \\
\midrule
\textcolor{mcA}{\textbf{A}}\ draft & \no & \no & \no & \no & \no & \no \\
\textcolor{mcA}{\textbf{A}}\ revision & \yes & \yes & \no & \no & \no & \no \\
\textcolor{mcB}{\textbf{B}}\ review & \yes & \no & \no & \yes & \yes$^{\dagger}$ & \no \\
\textcolor{mcC}{\textbf{C}}\ verification & \no & \no & \yes & \yes & \no & \yes$^{\ddagger}$ \\
\bottomrule
\end{tabular}

\vspace{2pt}
{\scriptsize $^{\dagger}$When $t<T-1$.\quad $^{\ddagger}$When $c_t=$ \emph{gui}.}
\end{table}

\paragraph{Format screen.}
Both the initial draft $z_t^{(0)}$ and the revised draft $z_t^{(1)}$ pass through the same deterministic screen. A draft is retained only if it contains two or three nonempty segments separated by ``$|$'', comprises at most 45 whitespace-separated words, contains no ``Action:'' or ``Thought:'' prefixes, and matches none of the outcome-claim blacklist terms: being killed, dying, or being slain; eliminating or defeating; task completion; taking, dealing, or dealt damage; or being within melee, attack, striking, or general reach. A draft that fails the screen is treated as empty.

\paragraph{Cue-guided revision.}
Reviewer $B$ inspects every candidate step, including those whose initial draft is empty, and returns either \emph{none} or one category from $\mathcal{V}_{\text{cue}}$. If $c_t=$ \emph{none}, $z_t^{(0)}$ is kept as the candidate $\hat{z}_t$. Otherwise, Teacher $A$ is queried again with its original context $h_t$, its initial draft $z_t^{(0)}$, and the fixed reminder $\phi(c_t)$ in Table~\ref{tab:supp-cues}, and is instructed to revise only if needed, to use only information available before the target action, and not to assume that the cue is correct. The screened revision $z_t^{(1)}$ then replaces $z_t^{(0)}$ as the candidate $\hat{z}_t$.

\begin{table}[!ht]
\centering
\caption{Closed cue vocabulary $\mathcal{V}_{\text{cue}}$ and the corresponding fixed reminder $\phi(c_t)$ sent to Teacher $A$.}
\label{tab:supp-cues}
\scriptsize
\begin{tabular}{@{}l@{\hspace{6pt}}l@{}}
\toprule
Category $c_t$ & Reminder $\phi(c_t)$ \\
\midrule
task & Recheck the task instruction. \\
target & Recheck the target and its position in the pre-action frame. \\
crosshair & Recheck the crosshair in the pre-action frame. \\
hotbar & Recheck the selected item and hotbar in the pre-action frame. \\
hud & Recheck the visible HUD in the pre-action frame. \\
terrain & Recheck the blocks and terrain in the pre-action frame. \\
gui & Recheck the visible interface in the pre-action frame. \\
history & Recheck the already-observed frame and previous actions. \\
\bottomrule
\end{tabular}
\end{table}

\paragraph{Verification and record integrity.}
Each role must return a single JSON object with exactly the expected fields (\{\emph{thought}\}, \{\emph{cue}\}, or \{\emph{grounded}, \emph{compatible}\}). A response that violates this schema invalidates the entire record, which is discarded and re-annotated from scratch, so every released record has completed all annotation passes at every candidate step. After annotation, each record is checked to ensure that its observations, actions, and step order are identical to the source demonstration.

\subsection{Evaluation Configuration}
The evaluation harness serves each policy with vLLM on a single GPU and follows the protocol of Section~\ref{sec:experiments}. At each decision step, the current pre-action frame $o_t$ is provided together with the 29-turn interaction history.

\section{Dataset Statistics}
Among records with at least one retained thought (Figure~\ref{fig:dataset-distributions}(c)), thought counts range from 1 to 10 and peak at 3 (11.5\% of all records).

\section{Annotation Audit}\label{app:annotation-audit}
\subsection{Audit Protocol}
\paragraph{Auditors.}
Each sampled thought is independently judged by three experts. Auditors judge every thought separately and do not see one another's labels.

\paragraph{Criteria.}
Auditors make the three judgments described in Section~\ref{sec:dataset:quality}, reported in Table~\ref{tab:supp-audit} as evidence-supported, future-information, and action-compatible, respectively. Thoughts whose claims cannot be confirmed or refuted from the available evidence are labeled \emph{unresolvable} rather than unsupported.

\paragraph{Aggregation.}
The final label for each criterion is determined by majority vote among the three auditors. Table~\ref{tab:supp-audit} reports the fraction of the 1{,}000 sampled thoughts that receive each label.

\subsection{Audit Results}
\begin{table}[!ht]
\centering
\caption{Independent audit of 1{,}000 retained thoughts.}
\label{tab:supp-audit}
\small
\begin{tabular}{@{}lr@{}}
\toprule
Evidence-supported rate & 92.3\% \\
Future-information rate & 3.4\% \\
Action-compatible rate & 95.1\% \\
Unresolvable from available evidence & 4.8\% \\
\bottomrule
\end{tabular}
\end{table}

Table~\ref{tab:supp-audit} summarizes the audit. Retained thoughts are well grounded in pre-action evidence: 92.3\% are judged evidence-supported, and only 4.8\% cannot be resolved from the available evidence, so that 97.0\% of resolvable thoughts are supported. Hindsight leakage is rare, with 96.6\% of thoughts free of any presupposed post-action outcome, indicating that restricting Reviewer $B$ to a single cue category keeps future information out of the supervision targets. The stated intentions are also consistent with the demonstrated controls in 95.1\% of cases. Because the auditors are independent of the annotation pipeline, these rates provide external confirmation that the verification stage of Section~\ref{sec:verification} yields thoughts that are both grounded and action-consistent.
\end{document}